\documentclass[sigconf,nonacm]{acmart}

\usepackage{booktabs}
\usepackage{graphicx}
\usepackage{amsmath}
\newcommand{\meanB}{\operatorname{mean}|B|}
\newcommand{\sdy}{\mathrm{sd}(y)}

\graphicspath{{figures/}{../figures/}}
\begin{document}

\title{Scale, Timing, and Structure Outside the Experts: Auditing Expert
       Specialisation in a Financial Mixture-of-Experts}

\author{Shun-Wen Lin}
\affiliation{\institution{Academia Sinica}\city{Taipei}\country{Taiwan}}
\email{b11901039@ntu.edu.tw}

\author{Mi-Yen Yeh}
\affiliation{\institution{Academia Sinica}\city{Taipei}\country{Taiwan}}
\email{miyen@iis.sinica.edu.tw}

\author{Wei-Pang Kao}
\affiliation{\institution{Academia Sinica}\city{Taipei}\country{Taiwan}}
\email{r12946017@ntu.edu.tw}

\begin{abstract}
Claims that mixture-of-experts models develop specialised experts usually rest on
per-expert statistics that are rarely tested against targeted controls. We audit four
such probes on 100 independently trained mixture-of-experts portfolio networks. Every
signal they report is removed by a control aimed at a specific alternative
explanation, shown not to depend on the routed experts, or smaller than a size fixed in
advance as negligible. The conventional statistic
for whether experts respond to market conditions mostly measures how much the experts'
outputs differ in size. Once that difference in size is removed, a small residual
remains, and it no
longer clears the threshold when market conditions are measured strictly before the
returns they are meant to explain. We also plant specialisations of known form and size
and check that the probe finds them, so each null result indicates roughly how large an effect the probe could have missed.
Independently trained runs agree on which stocks each expert holds no more after
training than before. Finally, the strongest causal evidence for specialisation,
that removing an expert hurts the portfolio most in the conditions it favoured, persists
when the routed experts, the router or the rest of the network is
re-initialised, so that signal is not evidence about the experts. We describe each
control, the failure it catches, and how cheaply each can be run.
\end{abstract}

\maketitle

\section{Introduction}
\label{sec:intro}

Specialisation in a mixture-of-experts model is usually read off per-expert statistics:
isolate an expert, correlate what it does with some property of the input, and report
that it has acquired a role. This paper asks what each of those statistics still reports
once a control aimed at its most likely alternative explanation is applied, and builds
one such control for each.

The setting is a Mixture-of-Experts portfolio network with two shared and four routed
experts, allocating $103$ Taiwanese equities. Our primary data are 100 models trained
independently from the same configuration, which lets every statistic be measured
against a population rather than a single run.

Three alternative explanations are consistent with what the probes report here. \textbf{Output scale}:
a statistic in return units rewards experts whose outputs merely differ.
\textbf{Timing}: when the window used to measure a condition overlaps the day whose
return the expert earns, part of any co-movement is mechanical rather than learned. And
\textbf{structure present without trained experts}: agreement across runs is no higher
after training than at the models' own initial weights, and the causal
ablation signal survives re-initialising only the routed experts, only the router, or
only the rest of the network.

The paper makes four contributions. Output scale is C1 (Section~\ref{sec:scale}) and
timing is C2 (Section~\ref{sec:timing}); structure-without-training splits in two, C3
being the ablation alignment (Section~\ref{sec:controls}) and C4 cross-run agreement
(Section~\ref{sec:recur}). Section~\ref{sec:positive} then checks the probe itself
against effects we plant, so each null result can be read as a bound on the size of
effect it would have found.

Section~\ref{sec:controls} carries the result we think is most useful to other
practitioners. The strongest evidence for specialisation would be causal, not just a
correlation: remove an expert, and the portfolio should suffer most in the conditions
that expert favoured. That alignment is real and highly significant here. It also
survives re-initialising the routed experts, survives re-initialising the router, and
survives re-initialising the entire rest of the network --- every single-component
control we can construct. A probe that reports the same answer whichever part of the
network is re-initialised is not reporting a property of that part.

Section~\ref{sec:setup} sets up the model, the statistics and the nulls;
Sections~\ref{sec:scale}--\ref{sec:recur} take the contributions in turn;
Section~\ref{sec:positive} tests the probe against planted effects; and
Section~\ref{sec:failures} collects the five failure modes and the control that catches
each. A companion paper \citep{lin2026beyond} analyses the returns of the same model
population.

\section{Related work}
\label{sec:related}

Recent work questions whether reported specialisation in mixture-of-experts models
survives scrutiny.
\citet{wang2026illusion} find a compact, domain-invariant coalition of experts absorbing
most routing mass across domains, layers and budgets, rather than the domain-specialised
division of labour usually reported; \citet{wang2026myth} show that because a router is a
linear map, expert-usage similarity tracks hidden-state geometry, so routing statistics
need not reflect expertise at all. Our contribution sits inside that line and is
methodological: not a further negative result, but the controls that separate the two
readings, and what each one costs to run.

These controls follow the parameter-randomisation test of \citet{adebayo2018}, which
asks whether an explanation changes once a trained network's weights are destroyed. That
test distinguishes \emph{cascading} randomisation, in which layers go cumulatively, from
\emph{independent} randomisation, in which one goes at a time. Only the
independent form identifies which component an effect depends on.
Section~\ref{sec:controls} carries that test into a mixture-of-experts, where the natural
components are the router, the routed experts and everything else, and shows that
comparing against a network with every weight re-initialised --- the random-network baseline of
\citet{zhang2018}, not the random-label control tasks of \citet{hewitt2019} --- is the
cascading form in its most extreme version, and that here that comparison gives the
wrong answer.

Two further literatures bear on the measurements. Work on whether independently trained
networks learn the same representations \citep{li2016, bansal2021}, and on permutation
symmetry between them \citep{entezari2022, ainsworth2023}, is what makes Hungarian
matching (Section~\ref{sec:recur}) necessary, and makes it essential that the null go
through the same matching. And planted-ground-truth benchmarks
for attribution \citep{yangkim2019bam, zhou2022attribution} are the precedent for the
positive control in Section~\ref{sec:positive}: insert an effect of known identity and
strength, and ask whether the method recovers it. We know of no comparable control for
\emph{expert-level} attribution in a mixture-of-experts, which is the gap
Section~\ref{sec:positive} fills.

% =====================================================================
\section{Setup and method}
\label{sec:setup}

\paragraph{Architecture and scope.}
The model is an EIIE-style portfolio network --- an \emph{ensemble of identical
independent evaluators}, meaning the same small network scores every stock in turn ---
whose feed-forward block is a sparsely
gated Mixture-of-Experts layer \citep{shazeer2017, fedus2022} with two pools: two
\emph{shared} experts, applied to every token, and four \emph{routed} experts, of which
a linear bias-free router selects the top two. The shared-plus-routed split follows
\citet{dai2024}. The layer computes
\begin{equation}
\label{eq:moe}
  \mathrm{MoE}(x) \;=\; W_{\mathrm{out}}\!\left(h_{\mathrm{shared}}(x)
    + h_{\mathrm{routed}}(x)\right) + x ,
\end{equation}
with $W_{\mathrm{out}}$ the layer's output projection, $d_{\mathrm{model}}=64$ and
expert width $256$. \textbf{Every claim in this paper is
scoped to the four routed experts}, which are what the specialisation literature means by
``experts'' in this architecture and what our controls re-initialise.

\paragraph{Population.}
Our primary data are \textbf{100 independently trained models} --- same configuration,
same data, 100 seeds --- evaluated on a held-out test window of $345$ scored days. The
universe is $103$ Taiwanese equities over 2016-01-04 to 2026-07-09, split
into $1{,}447$, $706$ and $345$ scored days of training, validation and test, as in the
companion paper. A second population of five
checkpoints from an earlier stage of this project, in which these probes first reported
specialisation --- the
\emph{undertrained} population, so called because their policy gradient had fallen to
zero, leaving them with far less training than their step count suggests --- is reported
in Appendix~\ref{app:dead} and never mixed with the primary population, the 100 trained
models.

\paragraph{Isolating an expert, and what that does not isolate.}
To measure what expert $e$ does, we replace the router with a constant one-hot gate on
$e$ and roll the resulting policy forward, giving a daily return series $y_e$. That
rollout works exactly as the model does in use: the same deterministic action, the same
fifteen largest stock weights renormalised to sum to one with nothing in cash, trading
from its own holdings of the day before, and returns after the same transaction cost. Two
properties of Equation~\ref{eq:moe} matter for everything that follows, and we state them
here because the controls in Section~\ref{sec:controls} turn on them.

First, the isolated return is not a property of expert $e$ alone. The shared experts,
$W_{\mathrm{out}}$, the heads, the residual path and the trunk all feed into $y_e$.
Re-initialising the whole network therefore changes all of these at once, not just the
expert we want to test.

Second, isolating an expert means fixing which expert is used, so the router is bypassed
and cannot change $B$; only its effect on the ablation matrix $D$ is evidence
(Section~\ref{sec:controls}).

\paragraph{Conditions and timing.}
For each expert $e$, we force the model to use only that expert and record the
portfolio's return each day (its \emph{isolated return}). We then ask how that daily
return moves with each of four market conditions. The answer is one number per expert
and condition, which we call a \emph{sensitivity}. The four conditions are
\emph{trend} (the equal-weight market return compounded over five days),
\emph{volatility} (the standard deviation of that market return over 21 days, day by day
rather than compounded), \emph{dispersion} (the standard deviation of the day's returns
across all 103 stocks) and \emph{breadth} (the fraction of those stocks that rose).

On each day, we subtract the average isolated return across experts, so each expert's
series measures how it did \emph{relative to its peers}. We also rescale each market
condition to mean zero and unit variance, using the test window's own mean and spread
and no other data, so the conditions are on a common scale. We then regress each expert's relative return on the four conditions
together:
\begin{equation}
\label{eq:B}
  B \;=\; \arg\min_{B} \; \lVert Y - M B^{\top} \rVert_F^2 ,
\end{equation}
where $Y$ holds the relative returns (days $\times$ experts) and $M$ the rescaled
conditions (days $\times$ 4). $B[e,c]$ (a partial regression slope) is how much expert $e$'s
relative return changes per one-standard-deviation move in condition $c$, holding the
other conditions fixed.

We report three timing settings because when a condition is measured changes what $B$
means. Under \textsc{orig}, trend and volatility are computed from windows that end on
the same day whose return the portfolio earns. They were not yet known when the
portfolio was chosen, and they partly shape that day's return. An expert can therefore
look sensitive to those conditions without reacting to anything. \textbf{Dispersion and breadth are
measured a day later still}, from the stock returns of the day after the one earned,
which had not happened yet. We use two corrections. \textsc{lag1} shifts every window
back so that all four conditions close strictly before the day whose return is earned;
because dispersion and breadth start a day later than trend and volatility, they shift
by two days and the other two by one. Under \textsc{orig+mkt}, we remove from each condition
the part that the day's market return predicts, and regress on what is left --- where the
\emph{day's market return} means the equal-weight average return of the 103 stocks on the
day whose return is earned. A condition then gets credit only for the movement the
market's own move that day cannot explain. An expert whose stocks merely move more
strongly with the market than its peers' do no longer looks sensitive to conditions that
move with the market. That correction changes nothing about timing. Trend also moves with the day's market return (correlation
about $0.4$), so removing the market's part leaves less of trend to work with, and the
sensitivity to trend is measured less precisely. If expert
specialisation were real, it should show up under all three settings.
Section~\ref{sec:timing} reports all three, and Appendix~\ref{app:howcomputed} gives the
day-by-day windows.

\paragraph{Two statistics.} We report two statistics. The first is $\meanB$, the average
size of an expert's condition sensitivities; it is the statistic conventionally reported
for this kind of analysis, it carries return units, and it is the natural measure of how
strongly experts track market conditions. It also grows whenever the experts' returns
simply differ more from each other, whether or not those differences line up with the
conditions. The second, $S = \meanB / \sdy$, divides each expert's sensitivities by the
spread of \emph{that expert's own relative return} --- so in $\sdy$, $y$ is that
relative return, not the isolated return $y_e$ --- before the average is taken, so what
is left measures only how well the moves line up with the conditions. We report both, and $\sdy$ itself --- the average
of those per-expert spreads --- beside them, so that output scale is visible rather
than implicit.\footnote{Ratios in this paper are means of per-model ratios. Where the
ratio of pooled means differs materially, it is given once in parentheses.
Appendix~\ref{app:aggregation}, Table~\ref{tab:aggregation}, reconciles the two
aggregations.}

\paragraph{Nulls, and the multiplicity family.} Unless stated otherwise, every
comparison is against a \emph{component-matched} null: the trained model with only
its four routed experts re-initialised, on a fixed seed stream, 50 draws per model, with
the new weights drawn from the same distribution the trained ones were drawn from
before training. Each model's $S$ is divided by the average $S$ of its own 50 draws, and
$R$ is the mean of those per-model ratios; the $p$ beside such a ratio comes from a
one-sample $t$-test across the 100 models, on each model's standardised distance from
its own draws. Section~\ref{sec:controls} shows that changing this choice changes the
conclusions. Some quantities have no weights to re-initialise. For those we use a
\emph{permutation null} instead: the identical statistic recomputed with the labels
under test --- which expert, or which condition --- shuffled, so that everything except
the correspondence being tested survives. Its $p$ is the share of shuffled draws that
match or beat the observed value, over 20,000 draws.

We fixed 19 statistical tests in advance. Running many tests raises the chance that one
passes by luck, so we use a stricter bar. A test counts as significant only if its
$p$-value is below $0.05/19 \approx 0.0026$ (a Bonferroni correction), a bar we write as
$\alpha/19$, with $\alpha = 0.05$. The pre-registration first listed 17 tests, and two more were added
in dated addenda before their results were computed, after the first seventeen results
were known. With 17 tests the bar would have been $0.05/17 \approx 0.0029$. No $p$-value
in the paper falls between $0.0026$ and $0.0029$, so every verdict is the same under
either bar.

% =====================================================================
\section{The statistic is mostly scale}
\label{sec:scale}

\begin{figure*}[t]
  \centering
  \includegraphics[width=\textwidth]{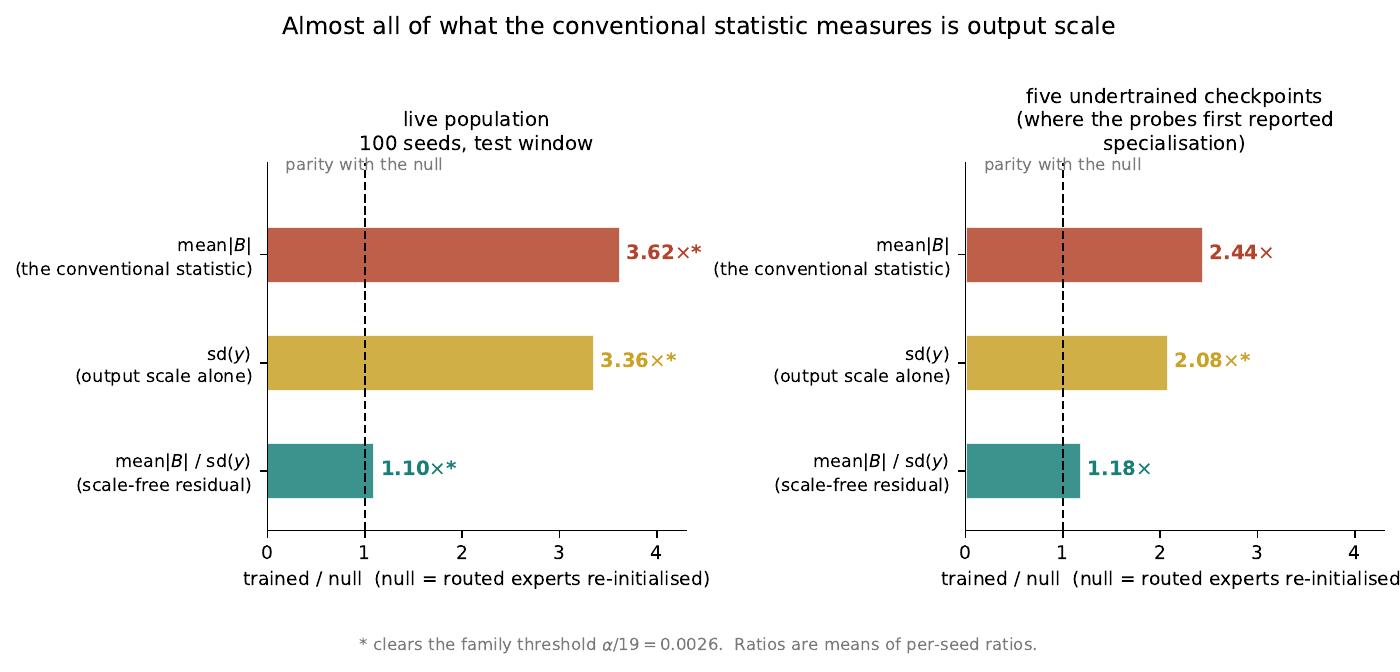}
  \caption{The conventional statistic against a component-matched null, on both
  populations. The raw statistic separates trained models from the null by a wide
  margin; so does output scale alone; what survives scaling is a residual near $1.1$.}
  \Description{Two panels of horizontal bars. For the primary 100-model population the raw
  mean |B| ratio is 3.62, the sd(y) ratio is 3.36 and the scale-free ratio S is
  1.10. For the five undertrained checkpoints the three bars are 2.44, 2.08 and 1.18. A
  dashed vertical line marks parity with the null at 1.0.}
  \label{fig:scale}
\end{figure*}

\begin{table}[t]
  \caption{Trained models relative to the component-matched null, \textsc{orig} timing.
  Ratios are means of per-model ratios; $\ast$ marks $p < \alpha/19$.}
  \label{tab:scale}
  \small
  \begin{tabular}{lcc}
    \toprule
    & primary, $n=100$ & undertrained, $n=5$ \\
    \midrule
    $\meanB$ (conventional)             & $3.62\times^{\ast}$ & $2.44\times$ \\
    $\sdy$ (scale alone)                & $3.36\times^{\ast}$ & $2.08\times^{\ast}$ \\
    $S = \meanB/\sdy$                   & $1.10\times^{\ast}$ & $1.18\times$ \\
    \bottomrule
  \end{tabular}
\end{table}

A statistic in return units rewards a model whose experts simply diverge from one
another, whether or not that divergence has anything to do with the conditions. The
question is how much of the separation the statistic reports is of that kind. The component-matched
null answers that directly.

On the primary population $\meanB$ puts trained models $3.62\times$ above the null ($p <
10^{-5}$). But output scale alone moves almost as far: $\sdy$, which involves no
condition at all, is $3.36\times$ the null's ($p < 10^{-5}$). Putting each expert on its
own scale leaves $1.10\times$ (Table~\ref{tab:scale}, Figure~\ref{fig:scale}). The
scale-free residual is $R = S_{\mathrm{trained}} /
S_{\mathrm{null}}$, so $R = 1$ means trained experts track the conditions no more than
routed experts re-initialised inside the same trained network do. Training does make the
routed experts drive visibly different
portfolios. Nearly all of what the conventional statistic measures is that difference,
and not how well experts track the conditions.

The undertrained checkpoints show the same shape more weakly: $2.44\times$ raw,
$2.08\times$ from scale and $R = 1.18$ scale-free, the last of which does not clear
$\alpha/19$ at $n=5$. So the scale artefact is \emph{larger on the better-trained
population}. That argues against the obvious defence, that the artefact is a pathology of
undertrained weights, and points instead to a property of the measurement.

$R$ near $1.1$ is small but not zero: at $n=100$ it clears the family threshold.
Section~\ref{sec:timing} asks what it is made of.

The pre-registration fixed a third statistic alongside these two: the share of an
expert's relative-return variance the conditions explain, adjusted for the number of
regressors. That share comes to $1.377$ times the null's under \textsc{orig} and $1.393$ under
\textsc{orig+mkt}, but $-2.423$ under \textsc{lag1}. A negative share is not a quantity
anything can be read from. The registration anticipated that these cells would be
uninterpretable, and they are, so we report them here and use them nowhere.

% =====================================================================
\section{Timing}
\label{sec:timing}

\begin{figure}[t]
  \centering
  \includegraphics[width=\columnwidth]{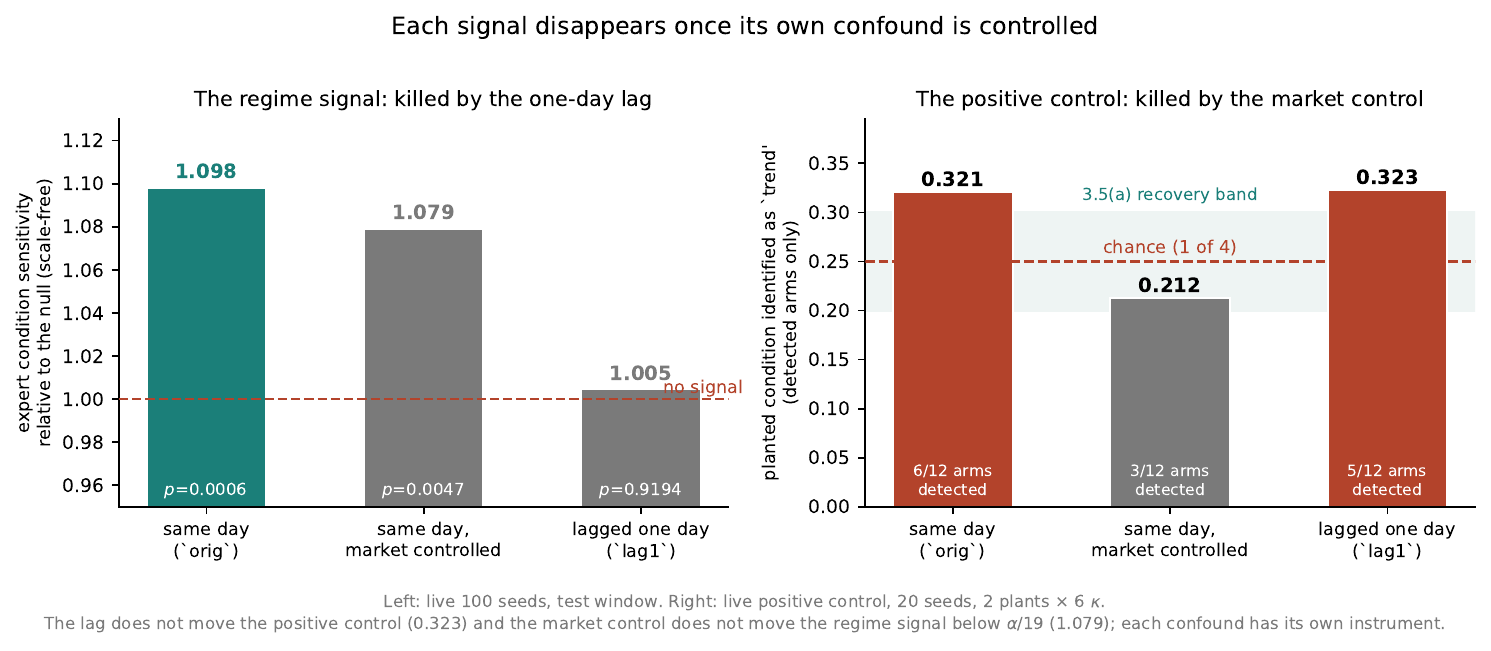}
  \caption{The scale-free residual $R$ --- the trained models' condition sensitivity
  divided by the null's --- under each of the three timings. Teal clears $\alpha/19$;
  grey does not.}
  \Description{One bar panel. The scale-free residual R is 1.098 under same-day timing
  (orig) with p equal to 0.0006, 1.079 with the market correction (orig plus mkt), and
  1.005 when every condition is measured before the day whose return is explained (lag1)
  with p equal to 0.92, against a dashed line at 1.0
  marking no signal.}
  \label{fig:positive}
\end{figure}

Two things can make an expert look condition-sensitive when it is not.
\textbf{Same-day information}: if the window used to measure a condition overlaps the day
whose return the expert earns, part of any co-movement is mechanical rather than learned.
\textbf{Market exposure (beta)}: an expert whose stocks tend to move more strongly with the
market than its peers' do --- a higher \emph{beta} --- will look sensitive to any
condition that moves with the market, without reacting to the condition itself. We
correct for each in turn --- measuring every condition before the day whose return is
explained (\textsc{lag1}) for the first, a market correction
(\textsc{orig+mkt}) for the second --- and report all three timings.

\paragraph{The residual does not clear the threshold under either correction.}
Section~\ref{sec:scale}'s scale-free residual $R$ is $1.098$ under \textsc{orig} ($p =
0.0006$, clearing $\alpha/19$). Under \textsc{orig+mkt}, which removes the day's market
move from each condition, $R$ falls to $1.079$ ($p = 0.0047$) and no longer clears. Under
\textsc{lag1}, which measures every condition before the day whose return is explained, $R$
falls to $1.005$ ($p = 0.92$; Figure~\ref{fig:positive}). Neither correction leaves a
signal that clears the threshold, and \textsc{lag1} brings the statistic to parity with
the null. We do not read the gap between $1.079$ and $1.005$ as separating same-day
information from market exposure (beta): no test compares the two corrections, and none of what
follows does so either. Both are cheap to run, so we recommend applying both.
Section~\ref{sec:positive} shows that the probe does find planted effects under these
timings, but roughly only those reaching about $1.329$ times the null under \textsc{lag1}
and about $1.235$ under \textsc{orig+mkt}, against the $1.005$ and $1.079$ the trained
models reach. Planted effects of that size were usually detected, so these null results speak against
effects that large; they say nothing about smaller ones, and under \textsc{orig+mkt}
detection was not reliable even at that size.

% =====================================================================
\section{Controls matched to components}
\label{sec:controls}

\begin{table}[t]
  \caption{Alignment is the average correlation between each expert's sensitivity
  pattern and the damage its removal causes. Random pairing matches each expert with a
  damage pattern drawn at random from the same model instead, showing the level reached
  by chance: in every row its
  mean is within $0.0091$ of zero and its spread is about $0.035$, so the column is left out here
  and given row by row in Table~\ref{tab:ablatefull}. The alignment survives
  re-initialising any single group of components and disappears only when the whole
  network is re-initialised. Every parameter belongs to exactly one of the three groups
  above the rule. $\dagger$ marks the rows that clear $\alpha/19$; those four $p$ all sit
  at the $0.00005$ floor that $20{,}000$ random pairings allow. $\delta(B)$ and
  $\delta(D)$ say how far the arm moved the sensitivities and the damages themselves,
  where $1$ is a change the size of the quantity. \emph{Everything else} is the trunk,
  the shared experts, $W_{\mathrm{out}}$ and the heads; the last row re-initialises all three
  groups at once. Every row is the same $100$ models.}
  \label{tab:ablate}
  \small
  \setlength{\tabcolsep}{4pt}
  \begin{tabular}{lcccc}
    \toprule
    what is re-initialised & alignment & $p$ & $\delta(B)$ & $\delta(D)$ \\
    \midrule
    nothing (trained reference) & $+0.4431$ & $<10^{-4}\,\dagger$ & --- & --- \\
    routed experts              & $+0.4509$ & $<10^{-4}\,\dagger$ & $1.047$ & $1.036$ \\
    router                      & $+0.4918$ & $<10^{-4}\,\dagger$ & $0.0000$ & $1.093$ \\
    everything else             & $+0.5144$ & $<10^{-4}\,\dagger$ & $1.488$ & $1.462$ \\
    \midrule
    whole network re-initialised & $-0.0681$ & $0.983$ & $1.384$ & $1.410$ \\
    \bottomrule
  \end{tabular}
\end{table}

A randomisation control is informative only if it destroys the component under test and
leaves the rest intact. This is the model parameter-randomisation test of
\citet{adebayo2018}. That test distinguishes \emph{cascading} randomisation, where layers are
destroyed cumulatively, from \emph{independent} randomisation, where one is destroyed at
a time; only the second identifies which component an effect lives in. Carried into a
Mixture-of-Experts, the components are the router, the four routed experts, and
everything else --- the trunk, the input projection, the shared experts, $W_{\mathrm{out}}$, the
norms and the heads. Those three groups partition the network, and this section
re-initialises each one alone. On the scale-free residual $R$ the choice of null reverses
the answer. Re-initialising one group at a time leaves the ablation alignment unchanged,
whichever of the three it is, and that result is the more informative of the two.

\paragraph{The common construction destroys too much.}
Re-initialising the entire network is the most extreme form of cascading randomisation.
By Equation~\ref{eq:moe}, it replaces the trunk, the shared experts, $W_{\mathrm{out}}$
and the router with random weights as well as the routed experts. It therefore asks
whether a trained network differs from a \emph{completely random} network, not whether
trained experts differ from \emph{random experts placed inside the same trained
network}. These are different questions, and here they have different answers.

\paragraph{Rebuilding the null reverses the direction.}
Take Section~\ref{sec:scale}'s scale-free residual $R$, the trained models' $S$ divided
by the null's, and compute it twice, changing only the null. With the whole network
re-initialised as the null, $R = 0.958$ ($p = 0.149$): trained experts appear, if
anything, to track the conditions \emph{less} than the null does. A network with no
trained weights at all cannot have learned any specialisation, so its higher $S$ shows
only that the statistic can be large without specialisation. With only the routed experts
re-initialised (the component-matched null of Section~\ref{sec:setup}), on the same 100
models and the same window, $R = 1.098$ ($p = 0.0006$). Training changes every component
at once, and their effects on $S$ need not point the same way, so a trained network that
fails to beat a fully random one can still contain experts that add something; only the
component-matched null separates the experts' contribution from the rest. So the choice
of null
matters: re-initialising the whole network does not merely weaken the effect, it reverses
its direction, turning a significant positive into an apparent null result.

\paragraph{No single-group control removes the alignment.}
The strongest evidence a specialisation claim can offer here is causal rather than
correlational: remove an expert and the portfolio should suffer most in the conditions
that expert favoured. Removing an expert means striking it from the router's choices, so
the top-two gate picks among the other three, and the damage is the day's portfolio
return with that expert available minus the return without it. We write $D[e,c]$ for the
damage's sensitivity to condition $c$, measured exactly as $B$ is, and the alignment is
the correlation across the four conditions between an expert's own $D$ row and its own
$B$ row, averaged over the four experts of all 100 models
(Appendix~\ref{app:howcomputed}). Each expert's correlation uses only four points, one
per condition, so it is noisy on its own; the statistic is reliable because it averages
over all 400 experts. On the 100 trained models, the alignment is $+0.4431$. Pairing
each expert's sensitivity pattern with a damage pattern drawn at random from the same
model instead gives essentially zero ($-0.0005$), so the match is far above chance.

Every parameter of the network belongs to exactly one of three groups --- the router,
the four routed experts, and everything else (the trunk, meaning the layers every input
passes through before the experts, together with the input projection, the shared experts,
$W_{\mathrm{out}}$, the normalisation layers and the output heads). We re-initialise
each group alone. The alignment holds in every case: $+0.4509$ with only the routed
experts re-initialised, $+0.4918$ with only the router re-initialised and $+0.5144$ with
only everything else re-initialised, against
$+0.4431$ for the trained reference and about zero for random pairing. All three clear
$\alpha/19$, and none falls below the trained reference
(Table~\ref{tab:ablate}). Only when the whole network is re-initialised does the
alignment go:
$-0.0681$, which random pairing matches ($p = 0.983$). We do not read anything into the
negative sign. Table~\ref{tab:ablatefull} puts each arm on the scale the
pre-registration used to decide this question.

Two checks confirm that the arms change what they claim to change: the router arm leaves
$B$ unchanged but moves $D$, and the everything-else arm moves both. For the sensitivity
matrix $B$ of Equation~\ref{eq:B} and the ablation matrix $D$, write $\delta(X) =
\operatorname{mean}|X_{\mathrm{arm}} - X_{\mathrm{trained}}| \,/\,
\operatorname{mean}|X_{\mathrm{trained}}|$: the average change per entry as a fraction of
the trained model's average entry, averaged over models. $\delta = 0$ means the arm left
the matrix unchanged; $\delta = 1$ means a change as large as the matrix itself. The
router arm gives $\delta(B) = 0$ exactly: $B$ is computed with the router replaced by a
fixed gate, so the router's weights never enter it (Section~\ref{sec:setup}). The same
arm gives $\delta(D) = 1.093$. $D$, by contrast, is measured in normal use, where the
router chooses which two experts to apply, so a new router changes it. The
everything-else arm gives $\delta(B) = 1.488$ and $\delta(D) = 1.462$. So the alignment
survives a manipulation that leaves $B$ untouched, and survives one that changes it by
more than its own size.

\paragraph{What this does and does not identify.}
No single group carries the alignment, contrary to the registered prediction that
re-initialising everything else would remove it. One
reading consistent with this: the alignment relates two quantities --- an expert's
condition sensitivity, and the damage its removal does --- that are computed from the
same forward pass, so re-initialising any one group perturbs both together and leaves their
correspondence intact.

Because the alignment disappears only when the whole network is re-initialised, some
training matters; since each single-group arm leaves two groups trained, these arms
cannot say whether one trained group would suffice.

The whole-network arm's lack of alignment is not a sign that the fully re-initialised
network is broken. Its isolated experts still vary from day to day as much as the others do: the
spread of an isolated expert's daily return is $145.1$ basis points, against the
everything-else arm's $144.5$. Removing an expert still costs the portfolio about as
much: mean $|D|$, the average cost of a removal, is $22.4$ basis points a day against
the trained network's $26.5$. And its router has not collapsed onto a few experts, which
by itself would make removing the others harmless: gate entropy, a measure of how evenly
the router spreads its weight over the four experts ($0$ if it always picks the same one,
$1$ if it uses all four equally), is $0.68$ against the trained network's $0.70$. So
neither output
scale, nor the size of the damage, nor a collapsed router separates that arm from the
ones where the alignment is intact.

What the four arms do establish is the claim this section needs: \textbf{the one piece of
causal evidence a specialisation claim could lean on here does not depend on what the
routed experts learned}.

\section{What recurs across runs}
\label{sec:recur}

\begin{figure*}[t]
  \centering
  \includegraphics[width=\textwidth]{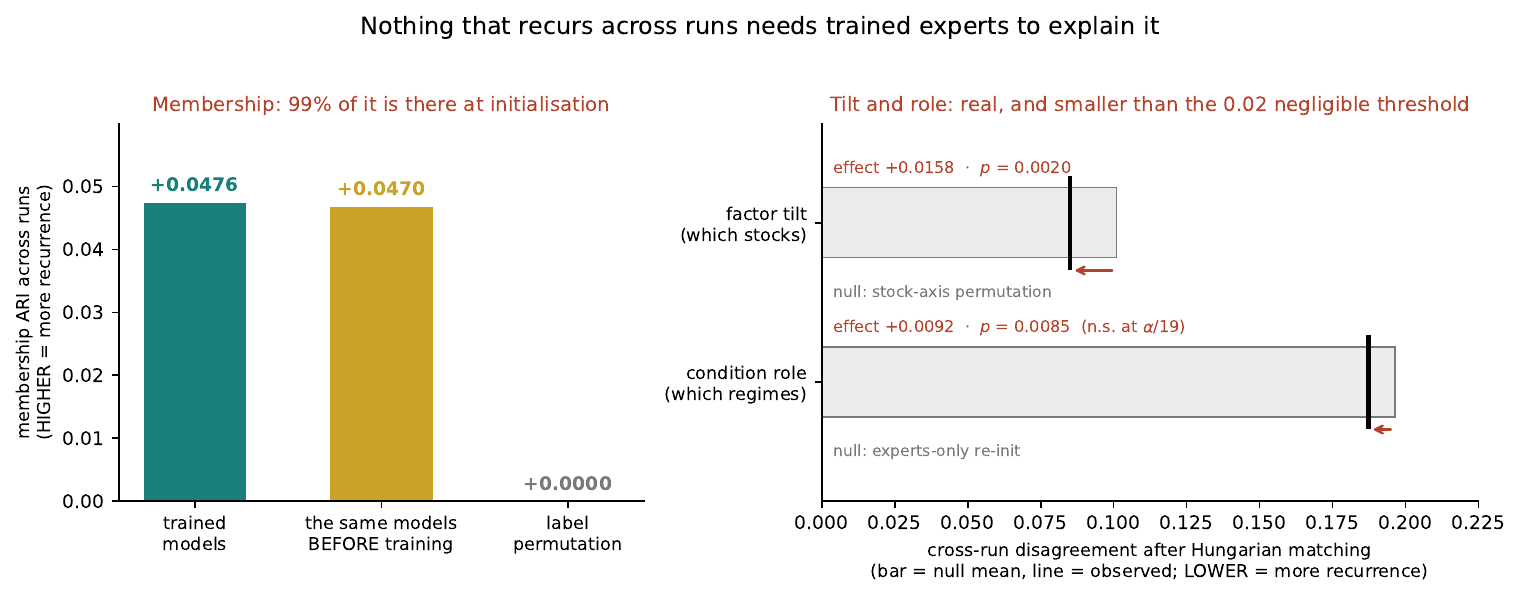}
  \caption{Cross-run recurrence against nulls put through the same matching. Left: agreement on
  membership, which expert holds which stocks,
  across runs, beside the same models before training; the label-permutation null is
  zero by construction of the adjusted Rand index. Right: stock preference and
  condition role disagreement after Hungarian matching.}
  \Description{Two panels. Left, three bars of membership ARI across runs: trained
  models 0.0476, the same models before training 0.0470, and a label permutation null at
  0.0000. Right, two horizontal bars of cross-run disagreement after matching: stock
  preference observed 0.085 against a null mean of 0.101, effect 0.0158 at p equal to 0.0020;
  condition role observed 0.187 against a null mean of 0.196, effect 0.0092 at p equal
  to 0.0085.}
  \label{fig:recur}
\end{figure*}

If experts acquire stable identities, separately trained runs of the same recipe should
produce recognisably similar experts; we say an expert property \emph{recurs} when it
does. Expert numbers are arbitrary --- expert 1 in one run need not correspond to expert
1 in another --- so before comparing runs we pair each run's experts with a reference
run's experts --- the lowest-numbered run --- by Hungarian matching, which picks the
pairing that makes matched experts as similar as possible. Because the matching picks
the most similar pairing, the matching alone makes runs look alike, even when their
experts are unrelated. The null must therefore go through the same matching: we apply
the identical centring and matching to every null draw. Comparing matched runs against
an unmatched null would report agreement across runs that the matching itself created.

\paragraph{Membership agrees as much before training as after.}
\emph{Membership} is which expert holds which stocks: for each run we average every
expert's weight on every stock over the test window under isolation, and label each stock
by the expert whose average weight on it is largest. The untrained arm is the same
procedure on the same models at their own initial weights, before training. Measure
agreement
between runs by adjusted Rand index --- which counts the pairs of stocks two runs place
together, or apart, in the same way, and corrects for the agreement two arbitrary
partitions would already show by chance. Trained models agree at $+0.0476$ --- weak
agreement on a scale where $1$ is identical partitions and $0$ is chance. Shuffling the
labels gives $+0.0000$, as the chance correction guarantees, so the informative
comparison is with the \emph{same 100 models at their own initial weights, before
training}, which agree at $+0.0470$ (Figure~\ref{fig:recur}, left).

The two figures differ by $+0.0006$. To judge whether a difference this small means
anything, we estimate how uncertain it is with a bootstrap. We draw 100 of the existing
models at random with replacement, so some appear twice and some not at all, recompute
both agreement figures on that draw, and repeat $2{,}000$ times. How much the difference
varies across draws shows how much it could have come out differently with another set
of 100 models. We draw models rather than pairs because the $4{,}950$ pairs of runs
behind each figure come from only 100 independent models, and both arms use the same draw
because they are the same models. The difference
stays within $[-0.0118, +0.0127]$ in $95\%$ of draws ($p = 0.96$), an interval that
comfortably includes zero. \textbf{The level of agreement is the same before and after
training}, and that is all these data support; we do not claim the trained partition is
inherited from the initial weights.

We describe each expert by two \emph{profiles}, short lists of numbers that act as its
fingerprint: its \emph{stock preference}, the kind of stocks it favours (13 numbers, one
per stock feature), and its \emph{condition role}, the kind of market in which it does
relatively well (its four condition sensitivities, its row of $B$). After
matching, we measure how much each profile differs across runs, as the standard
deviation across the 100 runs of each matched number, averaged over the numbers in the
profile. Less difference than the null means the profile recurs, and the effect we
report is the null's difference minus the observed one
(Appendix~\ref{app:howcomputed}). Both effects are differences measured the same way, so
they compare with each other but not with the membership figures above, which measure
agreement and run the other way.

\paragraph{Stock preference and role recur, negligibly.} Both profiles repeat across runs
slightly more than the null: stock preference by $0.0158$ ($p = 0.0020$) and condition
role by $0.0092$ ($p = 0.0085$; this test was added after the pre-registration, so it is
exploratory). But both effects, $0.0158$ and $0.0092$, are smaller than
$0.02$, the size the pre-registration fixed in advance as too small to matter. Across 100 runs, even a tiny effect becomes statistically
clear, so the size bound, not the $p$-value, decides. Condition role, the property
usually called specialisation, is also the one that recurs less. Full numbers are in
Table~\ref{tab:recur}.

\section{Can the probe find a known effect?}
\label{sec:positive}

A negative result is only as good as the probe's ability to find a real effect, so we
plant effects of known size and check whether the probe finds them.

To \emph{plant} an effect is to build a network in which each of the four experts
answers to one assigned condition by construction, so the right answer is known before
the probe is run; the result is a \emph{positive control}. We build it from the model's
own first routed expert, copied into all four slots, and then give each copy its own
condition; the copies are what make the ground truth exact, and they also mean a planted
network does not start from the trained population's baseline.

Write $m$ for the day's rescaled condition value, one column of $M$. The
\emph{magnitude} plant multiplies the expert's output $h$ by a factor that moves with its
condition, $h' = (1 + \kappa\, m)\, h$, every day, not only on days when the condition is
high, with the sign of $\kappa$ alternating between experts --- plus for the first and
third, minus for the second and fourth --- so the four do not move together.

The \emph{ranking} plant instead changes which stocks the expert favours. Each day the
expert's stock scores $s$, one per stock, become
\begin{equation}
\label{eq:rankplant}
s' \;=\; s + \kappa\, m\, \overline{|s|}\, d ,
\end{equation}
and $s'$ is then rescaled to the original size of $s$, so the size of the expert's output
does not change, only which stocks score highest. Here $\overline{|s|}$ is the average
size of that day's scores, which puts the shift on the scale of the scores themselves;
$d$ is a vector of 103 numbers, one per stock, each drawn at random from a standard
normal distribution once before any run and kept the same for every model and every day,
with a separate draw for each of the four experts; $m$ is the day's rescaled value of the
expert's assigned condition; and $\kappa$ sets the strength. On a day when the condition
is above normal ($m > 0$), the stocks on one side of $d$ are pushed up the ranking and
those on the other side down; below normal, the reverse; on a normal day ($m = 0$),
nothing changes.

$\kappa = 0$ is no planted effect. For the experts with a plus sign, $\kappa = 1$ doubles
the output when the condition stands one standard deviation above normal; for those with a
minus sign the same $\kappa$ removes the output. We fixed six values of $\kappa$ in
advance ($0.1$, $0.2$, $0.3$, $0.5$, $0.8$ and $1.0$), chosen to trace detection against
$\kappa$ rather than to fit a curve. Each combination of plant and $\kappa$ is one
\emph{arm}, and every arm runs on the same 20 models, the twenty lowest-numbered of the
100.

\emph{Detection} asks the first question: does the probe notice the planted effect at
all? The quantity compared is $S$ itself, the whole scale-free statistic, not the
planted expert's own coefficient. We compare each plant with a fake copy whose condition
series has been \emph{block-shuffled}. That series is cut into 21-day blocks and the
blocks are reordered. The fake changes the expert's output by exactly the same amounts,
but those changes no longer line up with the real market. A plant counts as detected
when the probe reports a larger sensitivity for the real plant than for its fake: more
than $1.2$ times larger on average, and with a paired comparison across the 20 models
clearing the bar for 17 tests, $\alpha/17 = 0.0029$. Every
detection verdict is unchanged at $\alpha/19$.

Under \textsc{orig} the magnitude plant is detected at \textbf{all six values of
$\kappa$}. Under \textsc{lag1} it is detected at every value except $\kappa = 0.1$, and
under \textsc{orig+mkt} at only three of the six values. Detection does not rise steadily
with $\kappa$: under \textsc{orig+mkt} the probe finds the plant at $\kappa = 0.2$ and
misses it at $\kappa = 0.3$ and at $\kappa = 1.0$ (Table~\ref{tab:plantsize}).

The ranking plant is detected at \textbf{none of the six values}, under any timing; on
the scale that Appendix~\ref{app:plantsize} puts both plants on, it stays between
$0.797$ and $1.110$, at or below the null. That is not because it is too weak to matter.
At $\kappa = 0.1$ it already replaces $6.94\%$ of an expert's fifteen holdings on days
when the expert's assigned condition stands one standard deviation above normal, against
$2.67\%$ on other days, and it moves the day's return by $22.5$ basis points against
$10.4$ --- more, at the same $\kappa$, than the magnitude plant moves holdings or
returns
(Appendix~\ref{app:plantsize}). Because $d$ is random, the stocks the plant favours have
no reason to earn more or less when the condition is high, so the plant changes what the
expert holds without making its returns move with the condition. A probe that relates
returns to conditions cannot see such a change. A real specialised expert would more
likely favour stocks that do well in its condition, which would show in its returns; the
ranking plant does not test that case. For the ranking plant there is nothing left for attribution to test, so we
report no attribution rates for it.

On the undertrained checkpoints not one of the 12 planted arms is detected under
\textsc{orig}, and only one is under \textsc{orig+mkt}
(Table~\ref{tab:trend}). The specialisation once reported for that population therefore
came from a probe that could barely find a known effect there (Appendix~\ref{app:dead}).

Attribution asks which condition the probe names for an expert, meaning the condition on
which that expert's sensitivity is largest in size. Among the arms it detects, the probe
names the planted condition in $0.346$ of cases
under \textsc{orig}, against a chance rate of $0.25$, with a $95\%$ interval of
$[0.281, 0.417]$ and $p = 0.0011$ when the model is the unit. That rate was not one of the
registered tests. The probe also shows a slight trend bias, naming \emph{trend} whatever was
planted ($0.321$ against $0.25$; not significant once each network counts as one unit),
and that bias disappears under the market correction. That disappearance hints at
market exposure (beta) but does not establish it (Appendix~\ref{app:trend}).

One caveat on the comparison with the trained models. Because the experts of a planted
network are copies, that network does not start from the trained population's baseline: under
\textsc{orig} a plant the probe detects can even score $0.957$ against the
component-matched null, below
the trained models' $1.098$. Appendix~\ref{app:plantsize} gives the numbers on both
scales.

So every negative result in this paper reads as one sentence: specialisation of this
kind, and at least this size, is not detected. That is not the same as absent.

\begin{table}[t]
  \caption{$R_{\mathrm{plant}}$ for the magnitude plant, by $\kappa$ and timing: the
  scale-free statistic with the plant in place, over the same statistic with the plant's
  condition series block-shuffled. \textbf{Bold} marks the arms that clear detection.
  $R_{\mathrm{plant}}$ is not the trained models' scale-free residual $R$, which is measured against the
  component-matched null instead; Appendix~\ref{app:plantsize} puts both on that null.}
  \label{tab:plantsize}
  \small
  \begin{tabular}{lccc}
    \toprule
    $\kappa$ & \textsc{orig} & \textsc{lag1} & \textsc{orig+mkt} \\
    \midrule
    $0.1$ & $\mathbf{1.313}$ & $1.265$ & $1.246$ \\
    $0.2$ & $\mathbf{1.417}$ & $\mathbf{1.314}$ & $\mathbf{1.244}$ \\
    $0.3$ & $\mathbf{1.403}$ & $\mathbf{1.334}$ & $1.237$ \\
    $0.5$ & $\mathbf{1.494}$ & $\mathbf{1.498}$ & $\mathbf{1.422}$ \\
    $0.8$ & $\mathbf{1.498}$ & $\mathbf{1.521}$ & $\mathbf{1.363}$ \\
    $1.0$ & $\mathbf{1.429}$ & $\mathbf{1.487}$ & $1.329$ \\
    \bottomrule
  \end{tabular}
\end{table}

\section{Failure modes}
\label{sec:failures}

\begin{table*}[t]
  \caption{Five ways to find expert specialisation that is not there, with the control
  that catches each. $R$ is Section~\ref{sec:scale}'s scale-free residual. Every row except the third is measured in this paper; the third we
  avoid by construction, putting every null through the same matching from the start.}
  \label{tab:failures}
  \small
  \begin{tabular}{p{0.26\textwidth}p{0.33\textwidth}p{0.33\textwidth}}
    \toprule
    failure & the answer it produced here & the control that catches it \\
    \midrule
    A statistic carrying output scale & $3.62\times$ separation from the null, of which almost all is $\sdy$ & Divide by $\sdy$ and report it beside the result \\
    \addlinespace
    A conditioning window overlapping the return day & $R$ at $1.098$ under \textsc{orig}, $p = 0.0006$ & Close every window strictly before the return day (\textsc{lag1}); $R$ goes to $1.005$ \\
    \addlinespace
    Matching the statistic but not the null & Agreement across runs created by the matching itself; we apply nulls put through the same matching throughout and so do not measure the uncontrolled version & Apply the identical centring, unit-norm and matching to every null draw \\
    \addlinespace
    Pooling correlated units as if independent & Trend bias at $p = 2.9 \times 10^{-4}$ by binomial over 480 units, which is $p = 0.013$ once the 20 networks they came from are the unit (Appendix~\ref{app:trend}) & Cluster the resample on the independent object --- here the model --- and report both \\
    \addlinespace
    A randomisation control that re-initialises more than the component under test & $R = 0.958$ against a whole-network null --- an apparent null result --- where the component-matched null gives $1.098$ & Re-initialise one named component at a time \\
    \bottomrule
  \end{tabular}
\end{table*}

Table~\ref{tab:failures} collects the five failures this paper instantiates. The common
thread is that each one makes a quantity look like evidence about the routed experts when
it is evidence about something else: output scale, the timing of the
conditioning window, the matching procedure itself, the units the test pools, or the
parts of the network the control left untouched. None of the five requires a coding error.
Each is a defensible choice that happens to admit an alternative explanation. And in
every case the control that distinguishes the two readings is cheap: usually a rescaling,
measuring the conditions before the day whose return is explained, or re-initialising a
named module rather than a whole network.

\section{Limitations and conclusion}
\label{sec:conc}

Our condition vocabulary is four coarse market descriptors. An expert specialised along
some axis we did not name would not show up here, and nothing in this paper excludes
that. The probe also cannot see a change in which stocks an expert favours
when that change does not alter how the expert's returns move with the conditions: a
planted change of that kind went undetected at all six values of $\kappa$, even where it
replaced a third of an expert's holdings. The architecture is one family, with four routed
experts and top-2 routing, in one asset-allocation task on one market. The 103 stocks
are the companion paper's hand-picked panel of survivors, $38$ of them added to the list
during the test window; this shapes the returns every expert earns, but every comparison
here is between models on that same panel. One-hot isolation
also probes the network off its own distribution: a router that never emits a one-hot
gate during training is being asked a question it was not trained to answer, and we have
not tested how much that matters. And we have no mechanism for why the ablation
alignment is so robust; the within-forward-pass explanation in
Section~\ref{sec:controls} is the reading the arms leave standing, not a demonstration.

What the paper claims is narrow. In this setting, every signal these probes report is
removed by a targeted control, shown not to depend on the routed experts, or smaller than
the size fixed in advance as negligible. The
conventional statistic is mostly output scale. The scale-free residual $R$ does not clear
the threshold once
every condition is measured strictly before the return day (\textsc{lag1}), which is the
timing problem we demonstrate. The probe's slight trend bias hints
at market exposure (beta) as a further explanation, which we did not test. The cross-run
agreement is the same as these models show at their own initial weights, before
training. And the causal alignment survives re-initialising any
single component of the network, including the routed experts themselves. \textbf{That
is not a demonstration that no expert specialisation exists}, here or in
mixture-of-experts models generally, and we do not argue that. What the paper
demonstrates is that these measurements do not establish specialisation, and that each
measurement has a cheap control that would have caught the problem.

Four controls follow directly and we have not run them. An arm that leaves exactly one
group trained would settle how much training the alignment needs, which the four arms
here cannot. Router-logit dispersion per arm would test whether the surviving alignment
tracks routing behaviour at all. A ranking plant that favours stocks which historically
do well in the assigned condition, chosen on training data only, would test whether the
probe sees realistic stock-choice specialisation. And a second architecture --- more
experts, or top-1 routing --- would show whether these failures are properties of this
model or of the probes.

\appendix
\label{app:start}

\section{How each quantity is computed}
\label{app:howcomputed}

\paragraph{When each condition is measured.} Write $r_t$ for the return from one day's
close to the next, and let the portfolio be chosen at the close of day $t$, so the return
it earns is $r_t$. Table~\ref{tab:windows} gives the windows each condition uses.

\begin{table}[h]
  \caption{Which days each condition is built from, relative to the return being earned.}
  \label{tab:windows}
  \small
  \begin{tabular}{lll}
    \toprule
    & \textsc{orig} & \textsc{lag1} \\
    \midrule
    return earned & $r_t$ & $r_t$ \\
    trend         & market $r_{t-4} \dots r_t$ & market $r_{t-5} \dots r_{t-1}$ \\
    volatility    & market $r_{t-20} \dots r_t$ & market $r_{t-21} \dots r_{t-1}$ \\
    dispersion    & stock returns of $r_{t+1}$ & stock returns of $r_{t-1}$ \\
    breadth       & stock returns of $r_{t+1}$ & stock returns of $r_{t-1}$ \\
    \bottomrule
  \end{tabular}
\end{table}

So under \textsc{orig} trend and volatility include the return being earned, and
dispersion and breadth are taken from the day after it; under \textsc{lag1} every
condition closes before it. \textsc{orig+mkt} uses \textsc{orig}'s windows, and before
fitting it removes from each condition the part the day's market return predicts, keeping
the residual; this gives exactly the same four sensitivities as including that market
return in the regression and discarding its own coefficient.

\paragraph{The ablation alignment.} For each day and expert we take the portfolio return
with every expert available and subtract the return with that expert struck from the
router's choices; that difference is the damage. The damage is centred across experts
each day, exactly as the isolated returns are, and regressed on the same rescaled
conditions, which gives $D[e,c]$ beside $B[e,c]$. For one model and one expert the
alignment is the correlation, across the four conditions, between that expert's damage
row and its own sensitivity row. A single correlation rests on only four points, so the
reported statistic is one average over all 400 experts; every model contributes all four
of its experts, so that is the same number as averaging within each model first and then
across models. The null re-pairs the rows inside each model: for each expert it draws one
of that model's four damage rows at random, independently of the other experts, so a
damage row can be used twice and the correct pairing is drawn a quarter of the time. This
is repeated 20,000 times.

Table~\ref{tab:ablatefull} gives every column of that calculation for all five arms, and
each column means the following. \emph{Alignment} is the observed average over the 400
experts. \emph{Random pairing} is the average of the 20,000 re-paired draws, with the
spread of those draws beside it. \emph{Excess} is the alignment minus the random
pairing's average. The $z$ is that excess divided by the random pairings' standard
deviation. The $p$ is the share of the 20,000 draws that match or beat the alignment, so
its smallest possible value is $1/20{,}001$. \emph{Rel.} is the arm's excess divided by
the trained reference's excess.

That last column is the one the pre-registration decided this question on: at or above
$0.50$ the alignment was to be called largely mechanical, below $0.20$ it was to be
called dependent on trained experts, and in between it was to be reported as a bound.
(The addendum writes that ratio $R$; it is not Section~\ref{sec:scale}'s $R$.) The same
document fixed that an arm's excess is always shown with its own null rather than as a
bare difference from the trained arm's, which is why this table carries both.

\begin{table*}[t]
  \caption{Every column behind Table~\ref{tab:ablate}, primary cell. Random pairing is
  the mean and spread of the 20{,}000 re-paired draws. The four significant arms sit at
  the smallest $p$ those draws can give.}
  \label{tab:ablatefull}
  \small
  \begin{tabular}{lcccccccc}
    \toprule
    & & & \multicolumn{2}{c}{random pairing} & & & & \\
    \cmidrule(lr){4-5}
    what is re-initialised & $n$ & alignment & mean & sd & excess & $z$ & $p$ & rel. \\
    \midrule
    nothing (trained reference) & 100 & $+0.4431$ & $-0.00049$ & $0.0348$ & $+0.4436$ & $12.75$ & $0.00005$ & $1.000$ \\
    routed experts & 100 & $+0.4509$ & $+0.00345$ & $0.0341$ & $+0.4474$ & $13.12$ & $0.00005$ & $1.009$ \\
    router & 100 & $+0.4918$ & $+0.00852$ & $0.0364$ & $+0.4833$ & $13.26$ & $0.00005$ & $1.089$ \\
    everything else & 100 & $+0.5144$ & $+0.00910$ & $0.0356$ & $+0.5053$ & $14.18$ & $0.00005$ & $1.139$ \\
    whole network re-initialised & 100 & $-0.0681$ & $+0.00373$ & $0.0339$ & $-0.0718$ & $-2.12$ & $0.983$ & $-0.162$ \\
    \bottomrule
  \end{tabular}
\end{table*}

\paragraph{What recurs across runs.} Membership is the stock-to-expert labelling of
Section~\ref{sec:recur}. The \emph{stock preference} of an expert is the vector of
correlations, across the 103 stocks, between that expert's average weight and each of 13
stock features' profiles over the same stocks. The 13 are: past returns over 1, 5, 10 and
20 days; the price relative to its 5-, 20- and 60-day moving averages; the 14-day
relative strength index, the MACD histogram and the position within the Bollinger bands;
trading volume against its own average; realised volatility; and the stock's return rank
across the universe. The \emph{condition role} of an expert
is its four condition sensitivities. In both cases a run's four rows are centred across
experts and scaled to unit size, because a preference the whole network shares is not
expert specialisation. Hungarian matching then reorders one run's experts to minimise the
total distance to a reference run's rows --- the lowest-numbered run, and the same
reference run for every null draw --- and the statistic is the standard deviation across
the 100 runs of each matched number, averaged over all of them, so a \emph{lower} number
means more recurrence. The effect
quoted in Section~\ref{sec:recur} is the null's value minus the observed one, so a
positive effect means more recurrence than the null. The two nulls differ. For stock
preference the null shuffles which stock each feature value belongs to before the
correlations are computed. The role null shuffles nothing: it re-initialises each model's
four routed experts --- the component-matched null of Section~\ref{sec:setup} --- and
each null draw takes one such version of every model. The identical
centring, scaling and matching are applied to every null draw.

\section{The undertrained checkpoints}
\label{app:dead}

Five checkpoints from an earlier stage of this project are the population in which these
probes first reported expert specialisation. They are reported here, separately, because they behave differently from
the 100-model population in ways that matter for reading the original claims --- not as a
second estimate of the same quantity.

On the scale decomposition of Section~\ref{sec:scale} they show the same shape, weaker:
$\meanB$ at $2.44\times$ the component-matched null, $\sdy$ alone at $2.08\times$, and
the scale-free residual $R = 1.18$ which does not clear $\alpha/19$ at $n = 5$ ($p = 0.038$).

Two differences are worth stating plainly. First, the scale artefact is \emph{smaller}
here than on the 100 trained models ($2.44\times$ against $3.62\times$), so it cannot be
dismissed as a pathology of undertrained weights. Second, and more consequentially, the
positive control of Section~\ref{sec:positive} \textbf{detects almost nothing} on these
checkpoints: no arm under \textsc{orig}, one under \textsc{orig+mkt}, out of twelve
planted arms covering both plant types. A probe that cannot find an effect of known identity and known
strength in a population is not in a position to report what that population's experts
specialise in, and no attribution rate computed there is readable.

Under the other timings $R$ on this population is $1.07\times$
(\textsc{lag1}) and $1.04\times$ (\textsc{orig+mkt}), neither clearing $\alpha/19$.

\section{What a planted effect does to the statistic}
\label{app:plantsize}

Table~\ref{tab:plantsize} reports $R_{\mathrm{plant}}$, the planted network's scale-free
statistic over the same network with the plant's condition series block-shuffled. The
trained models' scale-free residual $R$ divides by the component-matched null instead, so the two ratios are
not comparable as printed: the planted network's shuffled copy is a quieter baseline than
that null, which lifts $R_{\mathrm{plant}}$ above what the same effect would score as
$R$.

Dividing both by the same null makes them comparable. Over the detected arms of the
magnitude plant, the planted network's $S$ against the null's runs from $0.957$ to
$1.123$ under \textsc{orig}, from $1.329$ to $1.463$ under \textsc{lag1}, and from
$1.235$ to $1.353$ under \textsc{orig+mkt}. The trained models reach $1.098$, $1.005$
and $1.079$ on that same scale. So under \textsc{orig} the probe detects planted effects
as small as the one it reports on the trained models, or smaller, while under the two corrected
timings the smallest planted effect it detects is larger than anything the trained models
show.

One caveat on all of this. Because each planted network is built from one expert copied
four times (Section~\ref{sec:positive}), it does not start from the trained population's
baseline, and the comparison above is approximate for that reason.

On the same scale the ranking plant stays between $0.797$ and $1.110$ --- at or below the
null --- at every value of $\kappa$ and every timing, and it is never detected.

Both plants change what the isolated expert holds, and both change it when the assigned
condition runs high. Table~\ref{tab:plantwork} compares them: the share of the fifteen
holdings that differ from the unplanted run, split into days where the expert's condition
stands at least one standard deviation above normal and all other days, and the spread of
the resulting daily return difference. Up to $\kappa = 0.3$ the ranking plant moves holdings and
returns more than the magnitude plant, and at larger $\kappa$ it moves them by a similar
amount; for both plants the movement is two to three times larger on high-condition days
than on the rest. Neither plant makes that
difference line up with the condition: the correlation between the two stays between
$-0.018$ and $+0.010$ for every arm of either plant, so the correlation does not tell the
two apart. How they are built does. The magnitude plant multiplies the expert's whole
return by a factor that rises and falls with the condition, so whatever the expert earns
on average is scaled up when the condition is high and down when it is low --- a change
in average return per unit of condition, which is what $B$ measures. The ranking plant
puts the output back to its original size every day, so the condition cannot scale the
return at all, and because $d$ is random the stocks it favours have no reason to earn
more when the condition is high. It changes what the expert holds without changing how
its returns move with the conditions, which is the only channel the probe reads.

\begin{table}[t]
  \caption{What each plant does to an isolated expert, averaged over 20 models and four
  experts. \emph{held} is the percentage of the fifteen holdings that differ from the
  unplanted run, on days when the expert's assigned condition is at least one standard
  deviation above normal (\emph{hi}) and on all other days (\emph{oth.}). \emph{sd} is
  the spread of the daily return difference on high-condition days, in basis points. The
  ranking plant moves holdings and returns about as much as the magnitude plant, or more,
  and is never detected.}
  \label{tab:plantwork}
  \small
  \setlength{\tabcolsep}{4pt}
  \begin{tabular}{lcccccc}
    \toprule
    & \multicolumn{3}{c}{magnitude plant} & \multicolumn{3}{c}{ranking plant} \\
    \cmidrule(lr){2-4}\cmidrule(lr){5-7}
    $\kappa$ & held hi & held oth. & sd hi & held hi & held oth. & sd hi \\
    \midrule
    $0.1$ & $3.79$ & $1.55$ & $17.6$ & $6.94$ & $2.67$ & $22.5$ \\
    $0.2$ & $7.17$ & $2.96$ & $29.5$ & $12.82$ & $4.99$ & $35.5$ \\
    $0.3$ & $10.92$ & $4.30$ & $42.1$ & $17.63$ & $7.11$ & $46.0$ \\
    $0.5$ & $19.81$ & $7.14$ & $64.9$ & $24.89$ & $10.83$ & $62.9$ \\
    $0.8$ & $31.40$ & $11.45$ & $91.9$ & $32.06$ & $15.23$ & $80.7$ \\
    $1.0$ & $37.95$ & $14.32$ & $106.8$ & $35.37$ & $17.70$ & $88.7$ \\
    \bottomrule
  \end{tabular}
\end{table}

\section{Trend bias in the positive control}
\label{app:trend}

This appendix reports how often the probe names \emph{trend}, whatever was planted,
counting all four experts of every arm that clears detection. With one condition planted
per expert, an unbiased probe names \emph{trend} in a quarter of cases.

To say how uncertain that rate is, we estimate it with a \emph{cluster bootstrap}. We
draw 20 of the existing models at random with replacement, each drawn model bringing all
its experts and all of its detected arms with it, recompute the rate on that draw, and
repeat 10,000 times. We draw models rather than experts because four experts share a
network and the same 20 models are reused at every $\kappa$, so the 480 pooled units of
the \textsc{orig} column come from only 20 independent models; treating them as 480
independent ones would make the interval far too narrow.
Table~\ref{tab:trend} gives the resulting intervals.

Under \textsc{orig} the probe names \emph{trend} in $0.321$ of cases, against a chance
rate of $0.25$: a trend bias of about $7$ points, with a $95\%$ interval of $[0.258, 0.385]$.
On these data the choice of unit decides the verdict. Treating each of the 20 networks as
one unit gives $p = 0.013$, which does not clear this paper's threshold of
$\alpha/19 = 0.0026$, so by the rule we apply everywhere else it is \textbf{not} a
significant result. Treating every expert as an independent unit instead gives
$p = 2.9 \times 10^{-4}$, which would clear it comfortably. We report both.

\textsc{orig+mkt} shows no trend bias: $0.212$, interval $[0.142, 0.288]$,
$p = 0.84$. That is squarely at chance, and inside the recovery band $[0.20, 0.30]$ that
the pre-registration fixed in advance. So the probe reports a weak, non-significant
trend bias under \textsc{orig}, and no trend bias once the market
correction is applied. Nothing in the paper rests on it.

\begin{table}[t]
  \caption{Trend bias: how often the probe names \emph{trend}, whatever was planted, over
  detected arms, against a chance rate of $0.25$. ``mag.'' and ``rank.'' count the magnitude
  and ranking plants' detected arms. No rate clears $\alpha/19$. The interval and $p$ take
  the model as the unit; the binomial column instead treats all $20 \times 4$ experts per
  arm as independent.}
  \label{tab:trend}
  \small
  \setlength{\tabcolsep}{3.5pt}
  \begin{tabular}{lcccccc}
    \toprule
    timing & rate & CI$_{95}$ & $p$ & $p$ binom. & mag. & rank. \\
    \midrule
    \multicolumn{7}{l}{\emph{trained models, $n = 20$}} \\
    \textsc{orig} & $0.321$ & $[.258,.385]$ & $.013$ & $.00029$ & 6/6 & 0/6 \\
    \textsc{orig+mkt} & $\mathbf{0.212}$ & $[.142,.288]$ & $.84$ & $.92$ & 3/6 & 0/6 \\
    \textsc{lag1} & $0.323$ & $[.235,.410]$ & $.058$ & $.00067$ & 5/6 & 0/6 \\
    \midrule
    \multicolumn{7}{l}{\emph{undertrained checkpoints, $n = 5$}} \\
    \textsc{orig} & --- & --- & --- & --- & 0/6 & 0/6 \\
    \textsc{orig+mkt} & $0.250$ & --- & --- & --- & 1/6 & 0/6 \\
    \textsc{lag1} & --- & --- & --- & --- & 0/6 & 0/6 \\
    \bottomrule
  \end{tabular}
\end{table}

\section{Cross-run recurrence in full}
\label{app:recur}

\begin{table}[h]
  \caption{The three legs of Section~\ref{sec:recur}. Membership is an agreement measure,
  so higher is more recurrence; stock preference and condition role are disagreement after Hungarian matching,
  so lower is more recurrence, and the effect is null mean minus observed. Membership's
  label-permutation null is zero by construction of the adjusted Rand index. Intervals
  and $p$-values take the model as the unit.}
  \label{tab:recur}
  \small
  \setlength{\tabcolsep}{3.5pt}
  \begin{tabular}{lccccc}
    \toprule
    leg & obs. & null & effect & $p$ & negl. \\
    \midrule
    membership, trained & $+.0476$ & $+.0000$ & --- & --- & --- \\
    membership, before training & $+.0470$ & $+.0000$ & --- & --- & --- \\
    \quad difference & $+.0006$ & --- & --- & $0.96$ & --- \\
    \midrule
    stock preference & $.0851$ & $.1009$ & $+.0158$ & $.0020$ & yes \\
    condition role & $.1873$ & $.1964$ & $+.0092$ & $.0085$ & yes \\
    \bottomrule
  \end{tabular}
\end{table}

The membership difference carries a $95\%$ confidence interval of $[-0.0118, +0.0127]$
from resampling the 100 models, both arms on the same draw. Stock preference and role
are tested against $2{,}000$ null draws each, with the identical centring, unit-norm and
Hungarian steps applied to every draw. ``Negligible'' is the $0.02$ bound the
pre-registration fixed before these were run; both effects fall under it.

\paragraph{The momentum clones.} The companion paper \citep{lin2026beyond} trains 32 networks to copy a momentum
rule, and they beat buy-and-hold where most of the models here do not. Those networks
agree across runs at $+0.019$, slightly \emph{less} than the $+0.0476$ here rather than
within the $0.02$ of it the registration expected --- a different $0.02$ from the
negligibility bound --- so the registered form of ``capability and interpretability come
apart'' is not supported.

\section{Aggregation order}
\label{app:aggregation}

A ratio of two populations can be formed two ways: the mean over models of each model's
own ratio, or the ratio of the two pooled means. They are not equal, because the average
of ratios is not the ratio of averages. This paper uses the mean of per-model ratios
throughout, which is the convention the pre-registration fixed. The two differ by very
little here:

\begin{table}[h]
  \caption{Both aggregations, \textsc{orig} timing. The paper reports the first column.}
  \label{tab:aggregation}
  \small
  \begin{tabular}{llcc}
    \toprule
    population & statistic & mean of ratios & ratio of means \\
    \midrule
    primary, $n=100$ & $\meanB$             & $3.62$ & $3.39$ \\
                   & $\sdy$               & $3.36$ & $3.08$ \\
                   & $S$ (scale-free)      & $1.098$ & $1.094$ \\
    undertrained   & $\meanB$             & $2.44$ & $2.44$ \\
                   & $\sdy$               & $2.08$ & $2.06$ \\
                   & $S$ (scale-free)      & $1.185$ & $1.190$ \\
    \bottomrule
  \end{tabular}
\end{table}

No conclusion in this paper turns on the choice: the scale-free residual $R$ moves by $0.004$
on the 100 trained models and $0.005$ on the undertrained five. We record it because mixing
the two conventions within one document is an easy and invisible error, and because the
$\sdy$ row is the one place where the two round to different numbers
($2.08$ against $2.06$).

\section{Glossary and notation}
\label{app:glossary}

Tables~\ref{tab:glossary} and~\ref{tab:glossary2} gather the terms this paper uses in a technical sense. Each is
also defined in the body where it first appears; the tables are for reading out of order.

\begin{table*}[t]
  \caption{Glossary and notation.}
  \label{tab:glossary}
  \footnotesize
  \begin{tabular}{p{0.20\textwidth}p{0.63\textwidth}p{0.10\textwidth}}
    \toprule
    term & meaning & where \\
    \midrule
    adjusted Rand index & Agreement between two partitions of the same stocks, corrected for the agreement two arbitrary partitions would show by chance, so its expected value for random labels is zero and $1$ means identical partitions. & \S\ref{sec:recur} \\
    Hungarian matching & The pairing of one run's experts with another run's that makes the total distance between matched pairs as small as possible. & \S\ref{sec:recur} \\
    permutation null & The same statistic recomputed with the labels under test --- which expert, or which condition --- shuffled or redrawn at random, so only the correspondence being tested is destroyed. & \S\ref{sec:setup}, \S\ref{sec:controls}, \S\ref{sec:recur} \\
    component-matched null & The trained model with only the component under test re-initialised, everything else left trained. The default null here. & \S\ref{sec:setup} \\
    cascading randomisation & Weights destroyed cumulatively rather than one component at a time; re-initialising the whole network is its extreme case. & \S\ref{sec:related}, \S\ref{sec:controls} \\
    independent randomisation & One named component destroyed, the rest left trained. The only form that identifies which component an effect lives in. & \S\ref{sec:related}, \S\ref{sec:controls} \\
    plant, positive control & A network in which each expert is given one assigned condition by construction, so the right answer is known before the probe runs; the probe is then asked to find it. Two are planted: the \emph{magnitude} plant scales an expert's output up and down with its condition, and the \emph{ranking} plant holds that size fixed and changes which stocks the expert favours. & \S\ref{sec:positive} \\
    $\kappa$ & How strong a planted effect is, in both plants: $h' = (1 + \kappa m) h$ for the magnitude plant and Equation~\ref{eq:rankplant} for the ranking plant. The sign of $\kappa$ alternates between experts, so at one standard deviation above normal $\kappa = 1$ doubles a plus-sign expert's output and removes a minus-sign expert's. & \S\ref{sec:positive} \\
    block shuffle & A series cut into 21-day blocks and the blocks reordered: size and autocorrelation survive, but it no longer lines up with the market. & \S\ref{sec:positive} \\
    bootstrap & A way to estimate how uncertain a number is, by recomputing it on many random redraws of the models, each drawn with replacement, and reading off how much it varies. & \S\ref{sec:recur} \\
    cluster bootstrap & A bootstrap that draws whole models with replacement, each bringing all its experts, so units sharing a model are not counted as independent evidence. & Appendix~\ref{app:trend} \\
    Bonferroni & Dividing the significance level by the size of the test family; with $\alpha = 0.05$ and a family of 19, the threshold is $\alpha/19 = 0.0026$ for every test, except the detection rule of Section~\ref{sec:positive}, which uses $\alpha/17$ and whose verdicts are unchanged at $\alpha/19$. & \S\ref{sec:setup} \\
    isolated return & The portfolio's daily return when the model is forced to use only one expert. & \S\ref{sec:setup} \\
    relative return (centred across experts) & An expert's isolated return on a day with that day's average isolated return across experts subtracted, so it measures how the expert did relative to its peers. & \S\ref{sec:setup} \\
    sensitivity & How much an expert's relative return changes per one-standard-deviation move in one market condition, holding the other conditions fixed. One number per expert and condition: the entries of $B$, a partial regression slope. & \S\ref{sec:setup} \\
    $B$ & The matrix of those sensitivities, from Equation~\ref{eq:B}: $B[e,c]$ for expert $e$ and condition $c$. & \S\ref{sec:setup} \\
    $\meanB$ & The conventional statistic: the average of $|B[e,c]|$ over all experts and conditions. Carries return units. & \S\ref{sec:setup}, \S\ref{sec:scale} \\
    $S = \meanB/\sdy$ & The scale-free statistic: each expert's sensitivities divided by the spread of that expert's own relative return, and only then averaged over experts and conditions. & \S\ref{sec:setup}, \S\ref{sec:scale} \\
    $R = S_{\mathrm{trained}}/S_{\mathrm{null}}$ & The scale-free residual: $S$ for the trained models over $S$ for the null, so $R = 1$ means no difference. The null is the component-matched one unless stated; \S\ref{sec:controls} computes $R$ once more with the whole network re-initialised instead. & \S\ref{sec:scale}, \S\ref{sec:timing}, \S\ref{sec:controls} \\
    $R_{\mathrm{plant}}$ & The same statistic for a planted network over its own block-shuffled copy. A different denominator from $R$, so the two are not interchangeable; Appendix~\ref{app:plantsize} puts both on the component-matched null. & \S\ref{sec:positive} \\
    $D$ & The ablation matrix: the day's portfolio return with an expert available minus the return with it struck from the router's choices, centred across experts and regressed on the conditions exactly as $B$ is. & \S\ref{sec:controls}, Appendix~\ref{app:howcomputed} \\
    alignment & The average correlation, across the four conditions, between an expert's sensitivity row and the damage its own removal causes. & \S\ref{sec:controls}, Appendix~\ref{app:howcomputed} \\
    random pairing & The same average with each expert's sensitivity row paired instead with a damage row drawn from the same model: the level the alignment reaches by chance. & \S\ref{sec:controls} \\
    membership & Which expert holds which stocks, compared between runs. & \S\ref{sec:recur} \\
    profile & A short list of numbers describing one expert, used as its fingerprint when runs are compared: its stock preference (13 numbers) or its condition role (4). & \S\ref{sec:recur} \\
    \bottomrule
  \end{tabular}
\end{table*}

\begin{table*}[t]
  \caption{Glossary and notation, continued.}
  \label{tab:glossary2}
  \footnotesize
  \begin{tabular}{p{0.20\textwidth}p{0.63\textwidth}p{0.10\textwidth}}
    \toprule
    term & meaning & where \\
    \midrule
    stock preference & One of the two profiles: the kind of stocks an expert favours, as 13 numbers, one per stock feature --- the correlation, across the 103 stocks, between the expert's average weight and that feature. The features are technical indicators, not asset-pricing factors, so we do not call this a factor tilt. & \S\ref{sec:recur} \\
    condition role & The other profile: the kind of market in which an expert does relatively well, as its four condition sensitivities, its row of $B$. Measured in \S\ref{sec:scale} and \S\ref{sec:timing}; its recurrence test was added after the pre-registration closed and is exploratory. & \S\ref{sec:recur} \\
    trunk, heads, norms & The layers every input passes through before the experts; the output layers that turn the network's state into scores; and the normalisation layers between them. & \S\ref{sec:controls} \\
    gate entropy & How evenly the router spreads its weight over the four experts, as a fraction of the most even it could be: $0$ if it always picks the same one, $1$ if it uses all four equally. & \S\ref{sec:controls} \\
    $y_e$, $y$ & Expert $e$'s isolated return series, one value per day; $y$ alone, as in $\sdy$, is that series centred across experts --- the relative return, not the isolated one. & \S\ref{sec:setup} \\
    $Y$, $M$ & The relative returns (days $\times$ experts) and the rescaled conditions (days $\times$ 4) that Equation~\ref{eq:B} fits. & \S\ref{sec:setup} \\
    $W_{\mathrm{out}}$ & The output projection of the Mixture-of-Experts layer, Equation~\ref{eq:moe}. & \S\ref{sec:setup} \\
    $\delta(X)$ & How far an arm moved a matrix: the average change per entry, as a fraction of the trained model's average entry, averaged over models. $X$ is $B$ or $D$; $\delta = 0$ means unchanged, $\delta = 1$ means a change as large as the matrix itself. & \S\ref{sec:controls} \\
    $m$ & The value of one condition on one day, after rescaling: the entry of $M$ the plants multiply $\kappa$ by. & \S\ref{sec:positive} \\
    $s$, $h$ & An expert's output on one day, carrying one score per stock. The magnitude plant multiplies it; the ranking plant shifts it along $d$ and then returns it to its original size. & \S\ref{sec:positive} \\
    $d$ & The ranking plant's fixed direction, Equation~\ref{eq:rankplant}: 103 numbers, one per stock, drawn from a standard normal distribution once before any run and reused for every model and day, with a separate draw per expert. Because it is random, the stocks it favours have no reason to do well in the assigned condition. & \S\ref{sec:positive} \\
    excess, $z$, rel. & An alignment minus its own random pairing's average; that excess in units of the random pairings' standard deviation; and an arm's excess as a fraction of the trained reference's. All three are reported in Appendix~\ref{app:howcomputed} rather than the body. & Appendix~\ref{app:howcomputed} \\
    \textsc{orig}, \textsc{lag1}, \textsc{orig+mkt} & The three timings: conditions measured no earlier than the return day; every condition measured strictly before it; and \textsc{orig} with the part of each condition that the earned day's equal-weight market return predicts removed before fitting. & \S\ref{sec:setup}, Appendix~\ref{app:howcomputed} \\
    EIIE & Ensemble of identical independent evaluators: the same small network scores every stock in turn. & \S\ref{sec:setup} \\
    routed, shared experts & The four experts a router selects between, and the two applied to every input. Every claim here is scoped to the routed four. & \S\ref{sec:setup} \\
    one-hot isolation & Replacing the router with a fixed gate on one expert, so that expert alone drives the portfolio. & \S\ref{sec:setup} \\
    arm & One configuration run and scored on its own: a plant and one value of $\kappa$ in \S\ref{sec:positive}, a re-initialised group of components in \S\ref{sec:controls}. & \S\ref{sec:positive} \\
    detection, attribution & Whether $S$ is larger for a plant than for its block-shuffled fake --- more than $1.2$ times larger, and clearing the bar for 17 tests, $\alpha/17 = 0.0029$ --- and, if so, whether the condition carrying that expert's largest sensitivity is the one that was planted. & \S\ref{sec:positive} \\
    trend bias & How often the probe names \emph{trend} whatever was planted; with one condition planted per expert, an unbiased probe names it in a quarter of cases. & Appendix~\ref{app:trend} \\
    recovery band & $[0.20, 0.30]$, the range of attribution rates the pre-registration fixed in advance as indistinguishable from chance. & Appendix~\ref{app:trend} \\
    pre-registration, addendum & The predictions and thresholds fixed before each run, and a dated extension of them fixed before its own run. & \S\ref{sec:setup} \\
    undertrained population & The five checkpoints from an earlier stage of this project in which these probes first reported specialisation. & \S\ref{sec:setup}, Appendix~\ref{app:dead} \\
    Frobenius norm $\lVert \cdot \rVert_F$ & The square root of the sum of a matrix's squared entries; Equation~\ref{eq:B} is the fit that minimises it. & \S\ref{sec:setup} \\
    market exposure (beta) & How strongly a portfolio's return moves with the market's: a beta of $1.2$ means it tends to move $1.2\%$ when the market moves $1\%$. Here every expert is fully invested, so experts differ in beta only through which stocks they hold and in what proportion. & \S\ref{sec:timing}, Appendix~\ref{app:trend} \\
    basis point & One hundredth of a percentage point. & \S\ref{sec:controls} \\
    \bottomrule
  \end{tabular}
\end{table*}

\bibliographystyle{ACM-Reference-Format}
\bibliography{refs}

\end{document}